%% file: acl_latex.tex
\documentclass[11pt]{article}

\usepackage[preprint]{acl}

\usepackage{times}
\usepackage{latexsym}

\usepackage[T1]{fontenc}

\usepackage[utf8]{inputenc}

\usepackage{microtype}

\usepackage{inconsolata}

\usepackage{graphicx}
\usepackage{amsmath,amssymb}
\usepackage{booktabs}
\usepackage{colortbl,tabularx,stfloats}
\definecolor{budgetred}{RGB}{160,32,32}
\definecolor{backbonerow}{RGB}{210,224,236}
\title{DLA: Decomposed Latent Attention for Looped Language Models}

\author{
  \textbf{Zhenhe Wu\textsuperscript{1}\footnotemark[2]},
  \textbf{Weihua He\textsuperscript{1}\footnotemark[2]},
  \textbf{Xinlai Kang\textsuperscript{1}},
  \textbf{Yaping Jin\textsuperscript{1}},
  \textbf{Haoyu Wang\textsuperscript{1}},
  \textbf{Hanlin Xu\textsuperscript{1}},
  \textbf{Weizhe Lin\textsuperscript{1}},\\
  \textbf{Yonghan Dong\textsuperscript{1}},
  \textbf{Yihang Lou\textsuperscript{2}},
  \textbf{Xianjie Wu\textsuperscript{3}},
  \textbf{Yaoyuan Wang\textsuperscript{1}},
  \textbf{Jie Hu\textsuperscript{1}},
  \textbf{Hanting Chen\textsuperscript{1}\footnotemark[1]}
  \\
  \\
  \textsuperscript{1}Huawei Technologies,
  \textsuperscript{2}Peking University,
  \textsuperscript{2}Beijing Information Science \& Technology University
  \\
  \texttt{\{wuzhenhe2,heweihua12,chenhanting\}@huawei.com}
}

\begin{document}
\maketitle
\footnotetext{$^*$Corresponding author.}
\footnotetext{$^\dagger$These authors contributed equally to this work.}

\begin{abstract}
Looped language models increase test-time computation by repeatedly applying shared Transformer layers, but storing key-value (KV) states from multiple loops introduces substantial inference memory overhead. We introduce Decomposed Latent Attention (DLA), which stores the full-dimensional mean across loops and compresses the remaining variation into low-dimensional contrast codes. Each loop reconstructs its historical KV states on demand. To address the discrepancy between parallel training and token-sequential inference, we further introduce DLA-SW, a sliding-window variant that retains exact KV states for recent tokens and completed compressed codes for distant history. When the training block fits within the window, block-parallel training preserves the cache dependencies of tokenwise decoding on the same prefix. DLA and DLA-SW are trained with the task loss only, without additional reconstruction supervision. We evaluate DLA and DLA-SW on Ouro-1.4B-Thinking and Huginn-3.5B across MATH-500, MBPP+, and QASPER using fixed cache hyperparameters. Averaged over these six settings, DLA reduces resident memory by 23.5\% relative to LLA, while DLA-SW reduces by 15.2\% relative to HLA. Across all twelve paired comparisons, the DLA variants improve task scores by 2.29 points on average.

\end{abstract}

\section{Introduction}
\label{sec:introduction}

Looped language models increase computational depth by repeatedly applying a shared stack of Transformer layers, offering a way to expand inference-time computation without a proportional increase in model parameters. This line of work extends from Universal Transformers~\citep{dehghani2019universal} to recent large-scale recurrent models such as Huginn~\citep{geiping2025huginn} and Ouro~\citep{zhu2025ouro}. Yet sharing weights does not eliminate the cost of maintaining autoregressive state. Each recurrent step produces distinct keys and values, and a conventional implementation stores a separate KV cache for every loop. Cache memory therefore grows with both context length and recurrence depth, limiting the deployment benefits of parameter sharing.

\begin{figure}[t]
  \includegraphics[width=\columnwidth]{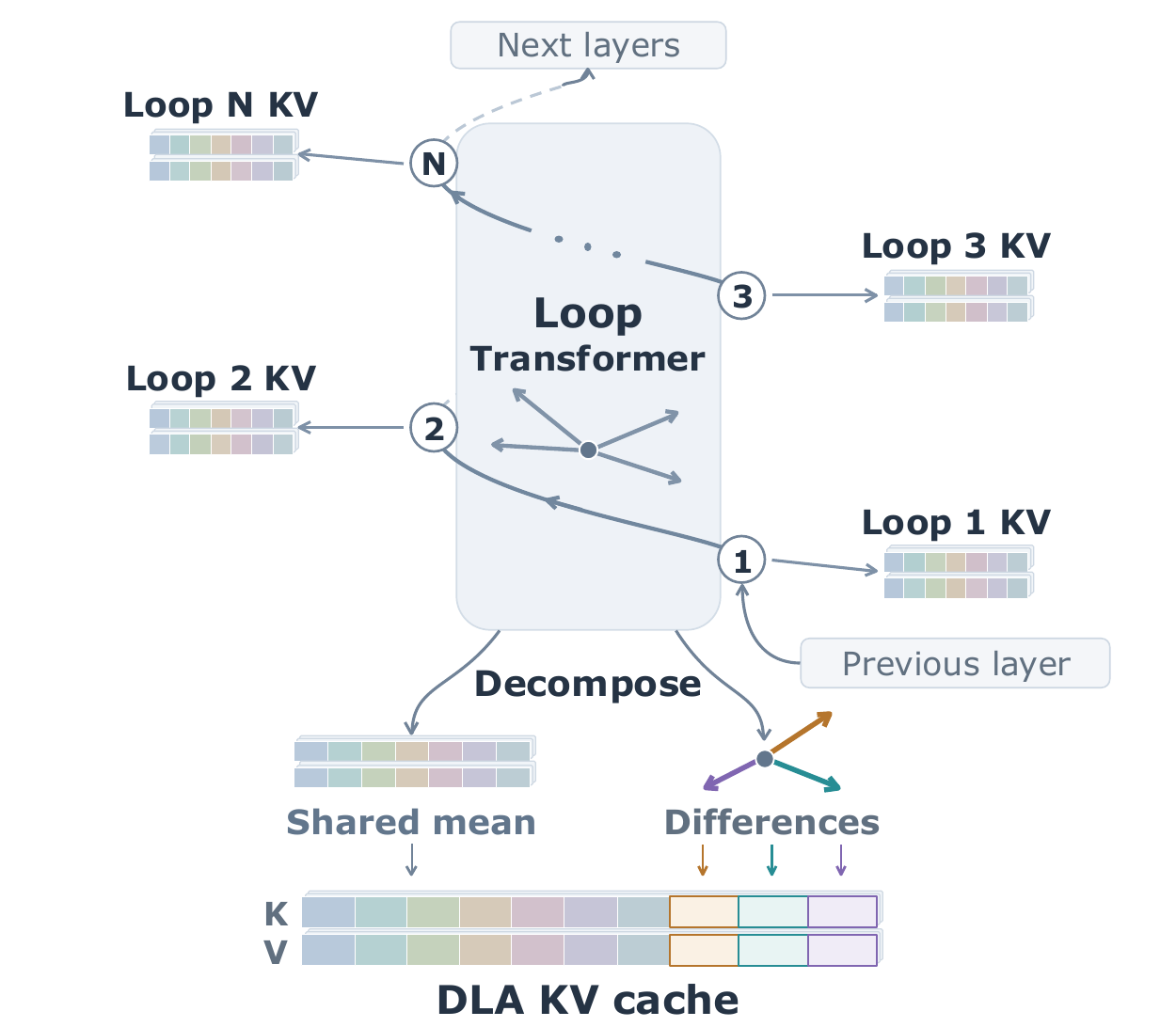}
  \caption{\textbf{Overview of DLA}. For each token, layer, and KV head, DLA decomposes the loop trajectory into a full-dimensional shared mean and compact codes for contrasts across loops. The mean is stored directly, while the contrasts are encoded and later decoded to reconstruct loop-specific KV states.}
  \label{fig:experiments}
\end{figure}

Offering a solution to reducing the KV
 cache cost, latent cache representations are receiving increasing attention. Multi-head Latent Attention (MLA)~\citep{deepseek2024v2} compresses KV states into a low-dimensional representation, while Looped Latent Attention (LLA)~\citep{oneill2026lla} specifically compresses cross-loop trajectories and reconstructs loop-specific states on demand. Hybrid Latent Attention (HLA)~\citep{chen2026hla} combines a recent window of exact KV states with latent attention over older tokens. However, when applying latent representations to looped KV caches, two obstacles get in the way: (1) KV states from different loops contain both shared information and loop-specific variation. Direct averaging removes the variation, while a joint low-rank bottleneck does not explicitly preserve the shared component. As a result, it is unclear how to allocate a limited storage budget between common content and loop-specific variation. (2) cross-loop compression introduces a dependency between cache construction and token processing. A token’s final code is available only after its last loop, but later tokens need this code during earlier loops. Strict token-sequential training respects this dependency at the cost of sequence parallelism, while parallel training with precomputed or approximated codes can expose the model to histories that differ from those encountered during decoding. Therefore, the training procedure needs to balance parallelism with faithful cache dependencies and reduce the mismatch between training and inference states.

To address the first obstacle, we decompose the recurrent KV states of each token, physical layer, attention head, and K/V type into a full-dimensional cross-loop mean and several loop contrasts. The mean is kept at its original channel dimension to represent the information shared across loops, while the contrasts are represented by an orthogonal basis along the loop dimension and compressed by compact learned projections. In this way, the cache stores the common reference once for all loops while representing loop-specific variation with compact contrast codes. To address the second obstacle, we design training procedures according to how the compressed cache is produced. Without a raw historical KV window, interleaved refinement updates groups of token codes so that subsequent groups can condition on refreshed histories from the compressed model. With a recent-token window, tokens within a sufficiently short block can use exact local KV states, while the distant codes they require have already been completed. The window therefore supports both local fidelity and block-parallel execution with cache dependencies that are consistent with sequential inference.

In this work we introduce Decomposed Latent Attention (DLA), a framework for cross-loop KV compression with two operating modes. For each physical layer and KV head, DLA separately represents keys and values as a full-dimensional loop mean plus low-dimensional contrast codes, and uses learned linear maps to reconstruct the state required by each loop. The original DLA mode retains only the decomposed codes for historical tokens in the recurrent stack and uses interleaved token groups to approximate recursive computation. We further introduce DLA-Sliding (DLA-SW), which maintains exact loop-specific KV states within a recent sliding window and processes contiguous blocks no longer than the window. This design allows DLA-SW to perform block-parallel training while preserving the cache read--write dependencies of token-sequential inference when processing the same prefix. After initialization from training-set activations, both modes jointly optimize the backbone and compression maps using only the task cross-entropy loss, without auxiliary distillation or reconstruction objectives. We evaluate Ouro-1.4B-Thinking and Huginn-3.5B on MATH-500, MBPP+, and the QASPER subset of LongBench. At matched total KV code width, DLA reduces average resident memory from 13.311 to 10.177\,GiB relative to LLA (23.5\%). With a 128-token window for both methods, DLA-SW reduces average resident memory from 12.224 to 10.372\,GiB relative to HLA (15.2\%). Across the twelve paired comparisons, the DLA variants score 2.29 points higher on average.

Contributions of our work can be summarized as below.

\begin{itemize}
    \item \textbf{Structured cross-loop KV compression.} We introduce a mean-and-contrast cache representation that explicitly preserves the shared component of recurrent KV states while compressing loop-specific variation. The same representation supports a code-only historical cache in the recurrent stack and a sliding-window variant with exact recent KV states.
    \item \textbf{DLA-SW for training–inference consistency.}  We introduce DLA-SW, whose sliding-window training procedure preserves the cache read--write dependencies of token-sequential inference under the same prefix and block condition $B \leq W$.
    \item \textbf{Evaluation of task quality and memory usage.} Across paired backbone-task settings, DLA and DLA-SW achieve the highest score among compressed methods in most settings, introducing better quality-memory trade-off than LLA and HLA. 
\end{itemize}

\input{method}
\input{experimental_setup}
\input{main_results}
\input{analysis_discussion}

\input{relatedwork}

\section{Conclusion}

We introduced Decomposed Latent Attention (DLA), a structured method for compressing the recurrent KV trajectories of looped language models by storing a shared cross-loop mean and compact loop-specific contrast codes. DLA-SW further preserves the cache dependencies of token-sequential inference during block-parallel training by combining exact recent KV states with compressed distant history. Experiments are conducted on two looped backbones and three tasks to evaluate the task quality and memory usage. The code-only DLA used less mean resident memory than FullKV in all six settings. With a 128-token window, DLA-SW came within one accuracy point of FullKV on Ouro/MATH-500 and used 31.1\% less mean resident memory on Huginn/QASPER at a cost of 0.58 F1 points. With fixed cache hyperparameters across MATH-500, MBPP+, and QASPER on two backbones (Ouro and Huginn), DLA reduces average resident memory by 23.5\% relative to LLA and DLA-SW by 15.2\% relative to HLA, with an average gain of 2.29 task-score points across all twelve paired comparisons.

\bibliography{custom}

\end{document}

%% file: method.tex
\section{Method}
\label{sec:method}

A looped Transformer applies the same stack of layers \(n\) times. Each pass sees a different hidden state and produces its own keys and values. During autoregressive decoding, loop \(r\) at position \(t\) attends to the history of that same loop. Decomposed Latent Attention (DLA) represents the \(n\) states of each past token by one shared code and recovers the key and value for the requested loop on read. The sliding-window variant (DLA-SW) uses the same code for distant tokens and keeps the native states of recent tokens.

\begin{figure*}[t]
  \centering
  \includegraphics[width=\textwidth]{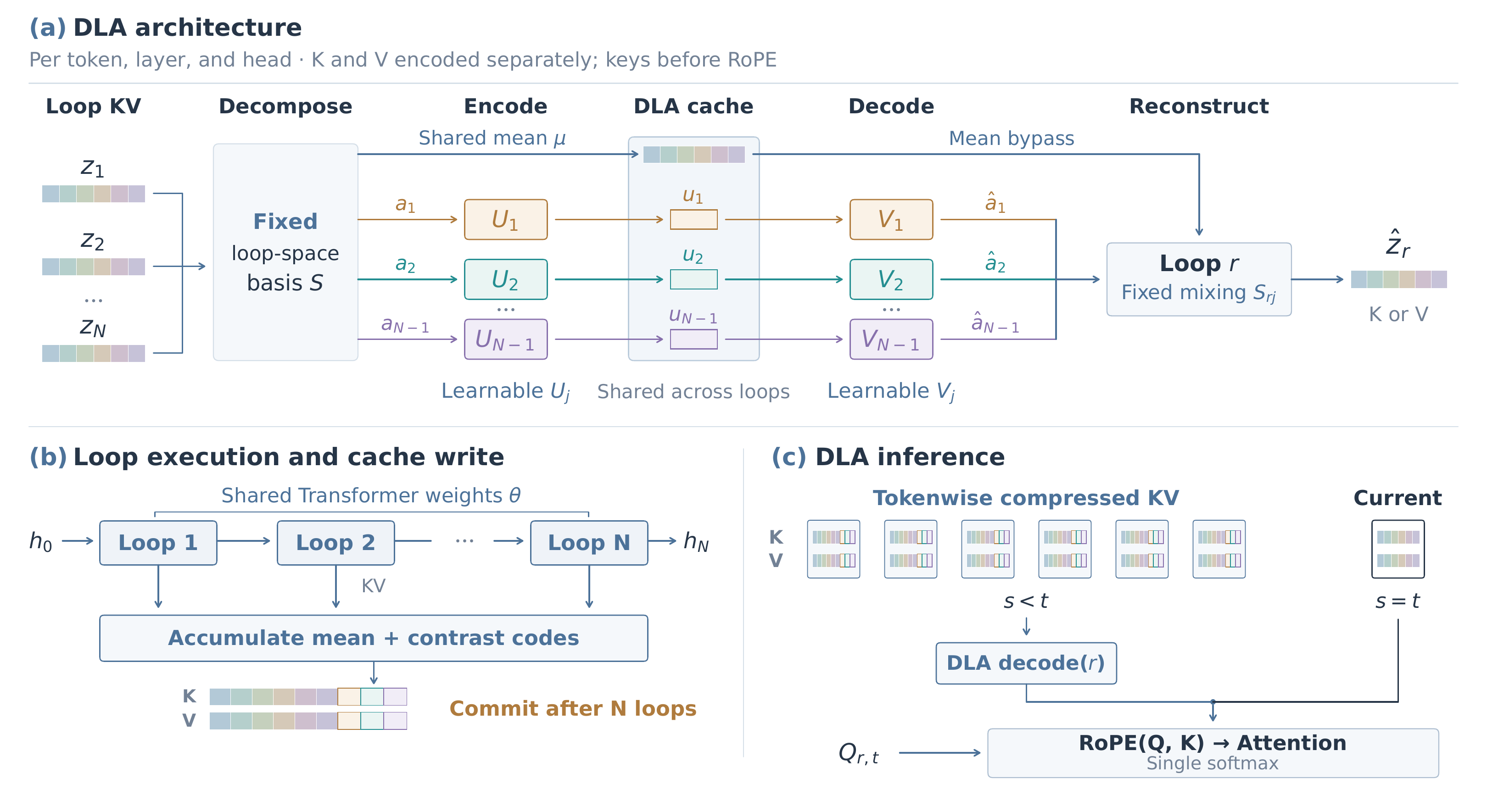}
  \caption{\textbf{Decomposed Latent Attention.} (a) The mean bypasses the
  bottleneck. Each contrast has a learned encoder and decoder, and row \(r\)
  of the fixed basis mixes the decoded contrasts for loop \(r\).
  (b) A token contributes to its code over successive loops and commits it
  after the last loop. (c) Each loop attends jointly to reconstructed
  historical KV and the current token's native KV.}
  \label{fig:dla-architecture}
\end{figure*}

\subsection{Decomposing the loop dimension}
\label{sec:dla-contrasts}

Fix a token \(t\), a physical layer in the recurrent stack, and one KV head.
Write \(z_{r,t}\in\mathbb{R}^{d}\) for that head's key or value vector in
loop \(r\in\{1,\ldots,n\}\). We apply the construction separately to keys
and values, using keys before rotary position encoding (RoPE).
Figure~\ref{fig:dla-architecture}(a) shows the two paths through the code.
The first carries the component shared across loops, the full-width mean
\(\mu_t=n^{-1}\sum_{r=1}^{n}z_{r,t}\). The second carries the variation
around this mean. Since \(\sum_r(z_{r,t}-\mu_t)=0\), that variation occupies
an \((n-1)\)-dimensional subspace along the loop axis.

Let the columns of \(S\in\mathbb{R}^{n\times(n-1)}\) be a fixed orthonormal
basis of \(\mathbf{1}^{\perp}\), where \(\mathbf{1}\in\mathbb{R}^n\) is the
all-ones vector. Each column specifies one weighted difference across loops.
For \(j=1,\ldots,n-1\), the contrast vectors and the inverse transform are
\begin{equation}
  \begin{aligned}
    a_{j,t} &= \sum_{r=1}^{n} S_{rj}z_{r,t},\\
    z_{r,t} &= \mu_t+\sum_{j=1}^{n-1} S_{rj}a_{j,t}.
  \end{aligned}
  \label{eq:dla-contrasts}
\end{equation}
The inverse follows from \(SS^\top=I_n-\mathbf{1}\mathbf{1}^\top/n\).
Thus the mean and contrasts recover the entire loop trajectory before
compression. Orthogonality here concerns the weights over loops. Each
\(a_{j,t}\) is itself a \(d\)-dimensional feature vector.

For every power-of-two depth \(n=2^k\), we use the same recursive family
of Sylvester--Hadamard matrices~\citep{sylvester1867inverse},
\begin{equation}
  H_1=[1],\qquad H_{2m}=
  \begin{bmatrix}H_m&H_m\\ H_m&-H_m\end{bmatrix}.
  \label{eq:dla-hadamard}
\end{equation}
The recursion gives \(H_n^\top H_n=nI_n\). The first column of
\(H_n/\sqrt n\) is \(\mathbf{1}/\sqrt n\), so its coefficient is
\(\sqrt n\,\mu_t\). DLA stores \(\mu_t\) directly. The other \(n-1\)
columns form an orthonormal basis of \(\mathbf{1}^{\perp}\). Each
has equally many positive and negative entries, so its contrast is the
difference of two sums of \(n/2\) loop vectors, scaled by \(1/\sqrt n\).
We order these columns by bit reversal. Column \(j\) of \(S\) is column
\(\operatorname{rev}_k(j)\) of \(H_n/\sqrt n\) under zero-based indexing
of \(H_n\), where \(\operatorname{rev}_k\) reverses the \(k\) bits of \(j\).

We use this basis for both Ouro ($n=4$) and Huginn ($n=32$). For arbitrary depth \(n\geq 2\), the Helmert basis~\citep{lancaster1965helmert}
gives another explicit construction of \(S\).
For \(1\le j<n\), its \(j\)-th contrast compares the first \(j\) loops with loop \(j+1\),
\begin{equation}
  a_{j,t}=
  \frac{\sum_{r=1}^{j} z_{r,t}-jz_{j+1,t}}{\sqrt{j(j+1)}}.
  \label{eq:dla-helmert}
\end{equation}
These coefficients sum to zero and give orthonormal columns for
Eq.~\eqref{eq:dla-contrasts}. Either construction fixes the loop coordinates
before learning the compression maps.

\subsection{Encoding, cache writes, and attention}
\label{sec:dla-cache}

For each contrast \(j\), let \(U_j\in\mathbb{R}^{p\times d}\) and
\(V_j\in\mathbb{R}^{d\times p}\) be bias-free linear maps with bottleneck
width \(p<d\). Each recurrent layer, KV head, and key or value type has
its own set of maps, shared across token positions. The encoder projects
each contrast independently. To recover \(\widehat z_{r,t}=D_r(c_t)\), the
decoder mixes the expanded contrasts using row \(r\) of \(S\) and adds the
stored mean,
\begin{align}
  u_{j,t} &= U_j a_{j,t},\notag\\
  c_t &= (\mu_t,u_{1,t},\ldots,u_{n-1,t}), \label{eq:dla-code}\\
  D_r(c_t) &= \mu_t+\sum_{j=1}^{n-1} S_{rj} V_j u_{j,t}.
  \label{eq:dla-decode}
\end{align}
In exact arithmetic, the zero column sums of \(S\) imply
\(n^{-1}\sum_r\widehat z_{r,t}=\mu_t\) for any learned maps.
The mean of the reconstructed loop states therefore equals the mean of the trajectory used to build the code, even when the bottleneck discards some variation.
For each key or value, its persistent
width is \(d+(n-1)p\) scalars per token in place of \(nd\).
We initialize \(U_j=P_j^\top\) and \(V_j=P_j\), where the columns of
\(P_j\) are the leading \(p\) eigenvectors of the uncentered second moment
of the corresponding native contrasts. After initialization, both maps
are independently trainable with the backbone under the language-model
cross-entropy objective.

\begin{figure*}[t]
  \centering
  \includegraphics[width=\textwidth]{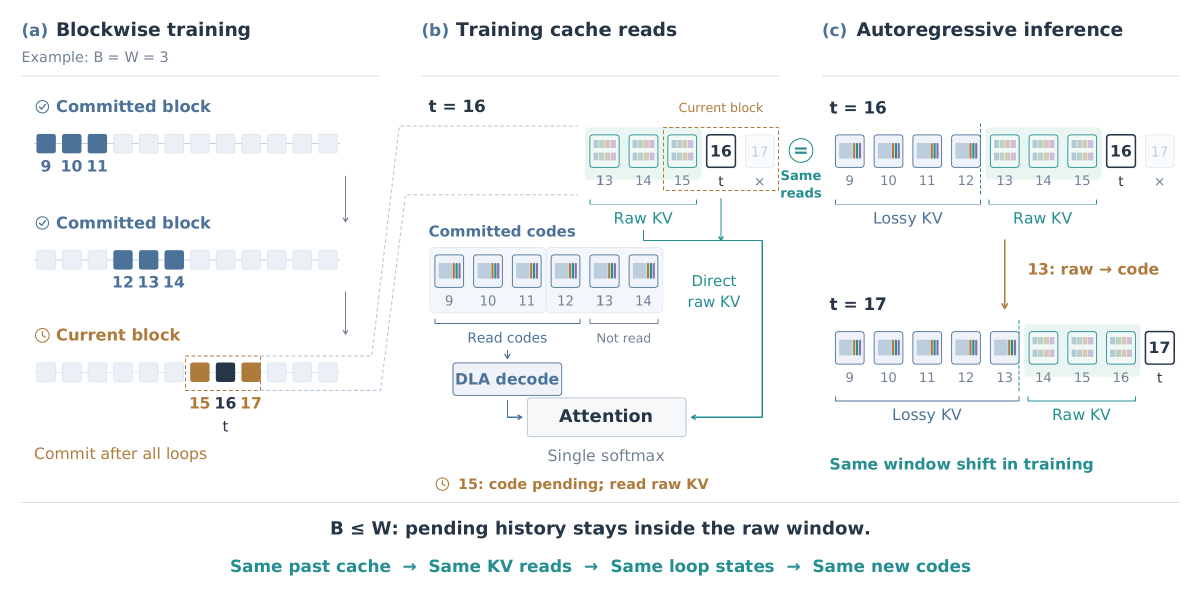}
  \caption{\textbf{Sliding-window DLA.} (a) Consecutive blocks commit their
  codes after all loops. (b) The query reads distant positions from codes
  and recent positions from native KV, including earlier positions in its
  own block. (c) The raw window moves by one position per query in both
  blockwise training and autoregressive inference.}
  \label{fig:dla-sliding}
\end{figure*}

At position \(t\), the code \(c_t\) becomes available after all \(n\) loops
have run. Linearity permits accumulation during the loop sweep since
\(u_{j,t}=\sum_r S_{rj}U_jz_{r,t}\). Each loop contributes its native KV,
computed against the history available at that step. Once the last loop
finishes, DLA appends \(c_t^K\) and \(c_t^V\) to the cache for subsequent
tokens (Figure~\ref{fig:dla-architecture}b). Within the current sweep,
loop \(r\) uses \(D_r(c_s)\) at each \(s<t\) and its freshly computed
\(z_{r,t}\) at \(s=t\).

Write \(k^{(t)}_{r,s},v^{(t)}_{r,s}\) for the key and value selected by this
read rule, and let \(R_s\) denote the rotary transformation at the original
position \(s\). With query \(q_{r,t}\), the head output is
\begin{equation}
  \begin{aligned}
    e_{r,t,s} &= \frac{(R_t q_{r,t})^\top (R_s k^{(t)}_{r,s})}{\sqrt d},\\
    \alpha_{r,t,s} &= \frac{\exp(e_{r,t,s})}{\sum_{i=1}^{t}\exp(e_{r,t,i})},\\
    o_{r,t} &= \sum_{s=1}^{t}\alpha_{r,t,s}\,v^{(t)}_{r,s}.
  \end{aligned}
  \label{eq:dla-attention}
\end{equation}
A reconstructed key thus receives the rotation of its source token. Values
enter the weighted sum directly. The single denominator normalizes over
the full causal prefix, including the current token
(Figure~\ref{fig:dla-architecture}c).

\subsection{DLA with a sliding window}
\label{sec:dla-sliding}

DLA-SW retains native per-loop KV for the most recent \(W\) completed tokens
alongside the code for every completed token. At query position \(t\), the
distance \(t-s\) determines which representation supplies position \(s\).
For either a key or a value at \(1\le s\le t\), the read rule is
\begin{equation}
  z^{(t)}_{r,s}=
  \begin{cases}
    D_r(c_s), & t-s>W,\\
    z_{r,s},  & t-s\le W.
  \end{cases}
  \label{eq:dla-window}
\end{equation}
Here \(W\) counts past tokens, with the current token included separately.
Both ranges feed the same attention in Eq.~\eqref{eq:dla-attention}. As
the query advances from \(t\) to \(t+1\), position \(t-W\), when present,
leaves the raw window. Its committed code supplies subsequent reads
(Figure~\ref{fig:dla-sliding}c). For \(T\) completed tokens the persistent
cache contains \(T[d+(n-1)p]+nd\min(T,W)\) scalars per recurrent layer,
KV head, and key or value type. Setting \(W=0\) recovers the DLA read rule.

\paragraph{Causal blockwise training.}
The raw window allows positions within a block to be processed in parallel
at each loop while preserving the cache dependencies of tokenwise decoding.
Partition the sequence into consecutive blocks of length \(B\le W\).
For a block starting at \(b\), any query \(t\) in the block and earlier
position \(s\) in the same block satisfy
\(1\le t-s\le B-1<W\). These positions therefore supply their native KV
at loop \(r\), which is available within that loop's causal block
computation. Conversely, every position satisfying \(s<t-W\) belongs to
an earlier block whose codes have already been committed. Recent positions
from earlier blocks also supply native KV, even though their codes exist.
The boundary \(t-W\) advances separately for each query within the block
(Figure~\ref{fig:dla-sliding}a,b).

After the final loop, we commit the block's codes and retain native KV for
the most recent \(W\) positions for the next block. Starting from the same prefix
cache, the blockwise and tokenwise computations thus read the same KV at
each causal position. For fixed parameters, input tokens, and initial
states, this gives the same loop states and newly committed codes in exact
arithmetic, by induction over blocks.

%% file: experimental_setup.tex
\section{Experimental Setup}
\label{sec:experimental-setup}

\paragraph{Backbone models.}
We evaluate two looped language models at fixed recurrence depths during
training and inference. Ouro-1.4B-Thinking~\citep{zhu2025ouro} runs a shared
stack of 24 layers four times. Each layer has 16 KV heads of dimension 128.
Huginn-3.5B~\citep{geiping2025huginn} runs a four-layer recurrent core
32 times, with 55 heads of dimension 96. Its two input layers and two output
layers run once and retain their native KV caches. For MATH, we extend
Huginn's rotary position table at its original frequencies to cover the
prompt and generation budget. For each task, all six
methods start from the same original checkpoint of the respective backbone.

\paragraph{Datasets.}
For mathematical reasoning, we train on all 7,500 training problems in
MATH~\citep{hendrycks2021math} and report final-answer accuracy on the 500
problems in MATH-500~\citep{lightman2023verify}, scored with
Math-Verify~\citep{kydlicek2025mathverify}.
For Python code generation, we train on the MBPP training
split~\citep{austin2021mbpp}. As in \citet[Sec.~2.2]{wei2024magicoder},
we check training descriptions and reference solutions for overlap with
evaluation tasks. We exclude matches by task ID, normalized description,
or normalized reference code. We report pass@1 on all 378 tasks in
\href{https://github.com/evalplus/mbppplus_release/releases/tag/v0.2.0}{MBPP+ v0.2.0} using EvalPlus
v0.3.1~\citep{liu2023evalplus}. A program must pass both the original and
additional tests. For document question answering, we train on the 2,593
questions over 888 papers in the QASPER v0.3 training
split~\citep{dasigi2021qasper} and evaluate on all 200 QASPER questions
in LongBench v1~\citep{bai2024longbench}. We average token-level F1 over
questions, taking the highest score over reference answers for each
question. We limit the QASPER context to 4,096 tokens including the output.
When an article exceeds the budget, we retain its beginning and end and
preserve the full question.

\paragraph{Baselines.}
\textbf{FullKV} stores each loop's native key and value for every
token. \textbf{Mean sharing} stores one mean key and one mean value
across loops per token and KV head. Every loop reads the same historical
pair, and the current token uses its native KV. Both baselines use only
backbone parameters. \textbf{LLA} retains the per-head cross-loop
encoder and decoder of Looped Latent Attention~\citep{oneill2026lla}. It compresses the
centered key and value trajectories separately and reconstructs the
requested loop's KV for every past position. \textbf{HLA} retains the
architecture of Hybrid Latent Attention~\citep{chen2026hla}. Each loop reads
native KV locally and attends directly to distant latents shared across heads.
The first loop has a dedicated latent, and the remaining loops share a
second latent. For both adaptations, we fine-tune the backbone and the
learned cache maps jointly using the same task cross-entropy (CE) as DLA.
This replaces the original distillation or attention-matching stages and
lets us compare cache architectures under common supervision.

\paragraph{Training and inference settings.}
DLA and DLA-SW use a bottleneck width of \(p=16\) for every contrast.
Their code width per head is 176 scalars per key or value on Ouro and 592
on Huginn. We match LLA to DLA in total key-plus-value code width per
head, allocating ranks \((132,220)\) to keys and values on Ouro and
\((444,740)\) on Huginn. For HLA, the first-loop and shared latent
widths are 256 and 512 on Ouro, and 192 and 384 on Huginn, respectively,
for keys and values separately. We train FullKV with ordinary
full-sequence causal attention. For Mean sharing, LLA, and DLA, we adapt the
interleaved parallel training of \citet[Sec.~3.1 and App.~D.6]{huang2026lrt}. We initialize the
historical codes in 128-token blocks, then refresh eight groups in order
of token position modulo eight. Positions in a group read the same cache
snapshot and commit their new codes together. Earlier positions whose
groups have yet to commit still supply their initial codes, so training
only approximates the cache history of tokenwise decoding.
For HLA and DLA-SW we use the \(W=128\) native KV window evaluated by
\citet[Sec.~5.1]{chen2026hla} and train both methods with causal blocks
of \(B=128\) tokens. For DLA-SW, this block size preserves the cache reads of tokenwise decoding on the same prefix (Section~\ref{sec:dla-sliding}). We evaluate the final checkpoints
with one greedy generation per example, capped at 8,192 new tokens for
MATH-500, 1,024 for MBPP+, and 128 for QASPER.

\paragraph{Other settings.}
We use eight accelerator cards for training and inference.
Training uses data parallelism with a global batch of up to 16 examples.
At inference, each accelerator card handles one request at a time. We train for one
epoch on MATH and QASPER and ten epochs on MBPP, with seed 42 and the
same example order across methods within each task and backbone. We
initialize learned cache maps from the original backbone's activations
on 64 training examples per task. The loss counts each supervised
response token, including EOS, once. We use AdamW~\citep{loshchilov2019adamw}
with peak learning rate \(5\times10^{-6}\) for both backbone and cache
maps, \(\beta_1=0.9\), \(\beta_2=0.95\), \(\epsilon=10^{-8}\), and gradient
norm clipping at 1.0. Weight decay is 0.01 on eligible backbone weights
and zero on cache maps. We warm up over the first 5\% of supervised tokens
on MATH and 3\% on MBPP and QASPER, then apply cosine decay. Training
uses FP32 parameters with BF16 mixed precision, and KV caches use BF16.

%% file: main_results.tex
\section{Main Results}
\label{sec:main-results}

\begin{table*}[!t]
  \centering
  \small
  \setlength{\tabcolsep}{1pt}
  \definecolor{methodrow}{gray}{0.89}
  \caption{Task scores (0--100) and memory (GiB).
  Param.\ mem.\ measures the memory occupied by the weights each method adds
  to the backbone for writing and reading cached KV.
  Parentheses give the ratio to DLA on the same backbone.
  Budget is the mean resident memory per request, including these weights.
  Bold marks the higher score and lower memory within each pair
  (LLA vs.\ DLA, HLA vs.\ DLA-SW). Gray rows identify our methods.
  \textcolor{budgetred}{Red} marks budgets more than 1\% above FullKV
  on the same backbone and task.}
  \label{tab:main-results}
  \begin{tabularx}{\textwidth}{>{\raggedright\arraybackslash}X*{7}{>{\centering\arraybackslash}X}}
    \toprule
    & & \multicolumn{2}{c}{MATH-500}
        & \multicolumn{2}{c}{MBPP+}
        & \multicolumn{2}{c}{QASPER (4K)}\\
    \cmidrule(lr){3-4}\cmidrule(lr){5-6}\cmidrule(l){7-8}
    Method & \mbox{Param.\ mem.} & Accuracy $\uparrow$ & Budget $\downarrow$
           & Pass@1 $\uparrow$ & Budget $\downarrow$
           & F1 $\uparrow$ & Budget $\downarrow$\\
    \midrule
    \rowcolor{backbonerow}
    \multicolumn{8}{c}{\textbf{Ouro}}\\
    \midrule
FullKV & 0.000 (0\(\times\)) & 47.40 & 6.090 & 50.26 & 5.513 & 39.79 & 8.137 \\
Mean sharing & 0.000 (0\(\times\)) & 43.40 & 5.532 & 37.30 & 5.386 & 41.74 & 6.043 \\
    \cmidrule{1-8}
LLA & 0.516 (14.7\(\times\)) & 41.80 & 6.114 & \textbf{48.15} & \textcolor{budgetred}{5.919} & \textbf{43.83} & 6.822 \\
    \rowcolor{methodrow}
DLA & \textbf{0.035} (1\(\times\)) & \textbf{44.40} & \textbf{5.623} & 42.06 & \textbf{5.438} & 41.78 & \textbf{6.340} \\
    \cmidrule{1-8}
HLA & 1.312 (37.3\(\times\)) & 44.60 & \textcolor{budgetred}{6.816} & \textbf{49.47} & \textcolor{budgetred}{6.767} & 30.34 & 7.012 \\
    \rowcolor{methodrow}
DLA-SW & \textbf{0.035} (1\(\times\)) & \textbf{46.40} & \textbf{5.711} & 46.83 & \textbf{5.532} & \textbf{41.98} & \textbf{6.434} \\
    \midrule
    \rowcolor{backbonerow}
    \multicolumn{8}{c}{\textbf{Huginn}}\\
    \midrule
FullKV & 0.000 (0\(\times\)) & 12.20 & 17.946 & 21.16 & 13.799 & 38.03 & 23.058 \\
Mean sharing & 0.000 (0\(\times\)) & 8.60 & 13.578 & 19.58 & 13.314 & 37.94 & 13.876 \\
    \cmidrule{1-8}
LLA & 5.962 (38.2\(\times\)) & 8.00 & \textcolor{budgetred}{20.274} & 19.58 & \textcolor{budgetred}{19.361} & \textbf{38.01} & 21.374 \\
    \rowcolor{methodrow}
DLA & \textbf{0.156} (1\(\times\)) & \textbf{10.60} & \textbf{14.553} & \textbf{21.96} & \textbf{13.549} & 35.51 & \textbf{15.561} \\
    \cmidrule{1-8}
HLA & 3.807 (24.4\(\times\)) & \textbf{10.60} & 17.577 & 20.11 & \textcolor{budgetred}{17.429} & 18.78 & 17.740 \\
    \rowcolor{methodrow}
DLA-SW & \textbf{0.156} (1\(\times\)) & 9.80 & \textbf{14.795} & \textbf{21.96} & \textbf{13.873} & \textbf{37.45} & \textbf{15.884} \\
    \bottomrule
  \end{tabularx}
\end{table*}

FullKV and Mean sharing define the two reference points in
Table~\ref{tab:main-results}. FullKV stores native KV states for every loop and serves as the expected upper reference for quality and cache cost, whereas mean sharing stores only the cross-loop mean and defines the baseline reference point. 

\paragraph{Quality under a memory constraint.}
For each of the six backbone--task settings, we compare the compressed
methods whose mean resident budget falls below FullKV. A DLA variant
achieves the highest score among these methods in four settings, including
one tie. On Ouro/MATH-500, DLA-SW reaches 46.40 accuracy, one point below
FullKV. On Ouro/MBPP+, DLA achieves the highest pass@1 below the FullKV budget (42.06 at 5.438\,GiB), while the higher-scoring LLA and HLA both exceed FullKV's memory cost. DLA-SW passes 177 of 378 problems (46.83 pass@1) at 5.532\,GiB, slightly above FullKV's 5.513\,GiB.
On Huginn, DLA ties HLA at 10.60 on MATH-500 and leads the eligible
methods at 21.96 on MBPP+. LLA leads the compressed methods on QASPER
on both backbones.

The horizontal groups give a second comparison with the same historical
KV access. At matched code width, DLA outscores LLA on both MATH-500 evaluations (by 2.60 accuracy points each). On Huginn/MBPP+, DLA passes 83 of 378 problems, compared with 74 for LLA (21.96 against 19.58 pass@1). At the same total KV code width, DLA uses 30.0\% less mean resident memory (13.549 against 19.361 GiB).
With the same native KV window, DLA-SW outscores HLA in four of six
settings, including gains of 11.64 and 18.67 F1 on Ouro/QASPER and
Huginn/QASPER. Across these twelve paired comparisons, the DLA variants
score higher in seven and use a lower mean resident budget in all twelve.

\paragraph{When cache compression reduces total memory.}
The budget includes backbone parameters, the parameters added for KV
compression, fixed buffers, and allocated persistent KV capacity.
For each saved request we take the
larger cache capacity across prefill and decoding, then average over all
test requests. For highlighting in Table~\ref{tab:main-results}, we use a
1\% tolerance relative to FullKV on the same backbone and task. A budget
is marked in red if it exceeds \(1.01\) times the FullKV budget.
In these cases, the cache savings fall short of the memory required for
the additional parameters and buffers. DLA stores
the mean directly and learns low-rank maps only for the loop contrasts.
LLA projects the full cross-loop trajectory~\citep[Sec.~3]{oneill2026lla}. Adding the raw
window to DLA requires cache storage but no further learned maps. On Ouro,
LLA and HLA use \(14.7\times\) and \(37.3\times\) as much memory for
their additional parameters as DLA. On Huginn the multiples are \(38.2\times\) and
\(24.4\times\). On Huginn/QASPER, for example, LLA's added weights occupy
5.806\,GiB more than DLA's (5.962 versus 0.156\,GiB). This difference
accounts for nearly all of the 5.813\,GiB gap between their mean resident budgets.

DLA stays below FullKV's mean budget in all six settings. DLA-SW does so in
four, exceeding FullKV only on MBPP+, by 0.34\% on Ouro and 0.54\%
on Huginn, where the fixed raw window accounts for a larger share of the
cache. LLA and HLA each exceed FullKV by more than 1\% in three settings.

%% file: analysis_discussion.tex
\begin{figure*}[!t]
  \centering
  \includegraphics[width=\textwidth]{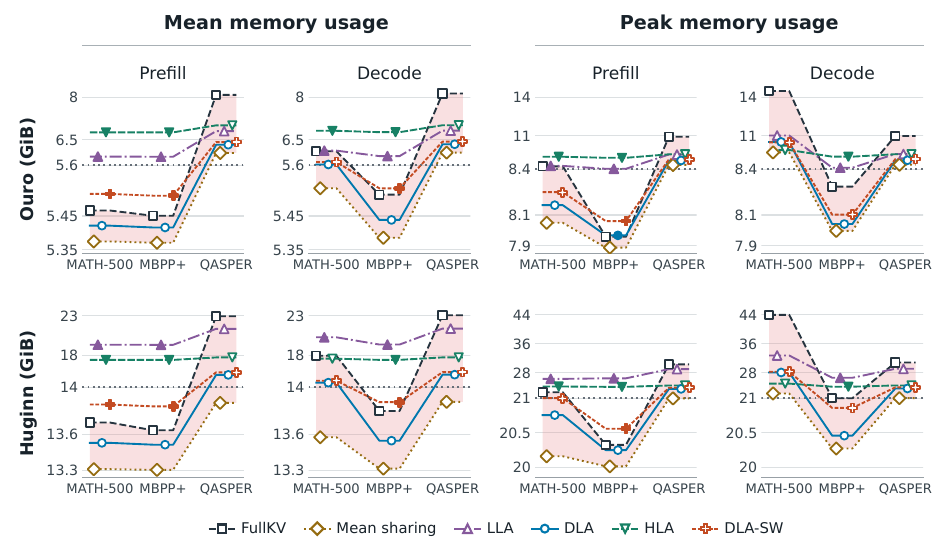}
  \caption{Inference memory (GiB). Means cover all test requests. Peaks use
  test-set maxima for Ouro/MATH-500 and selected long requests elsewhere.
  Each prefill/decode pair shares a piecewise-linear scale that expands the
  range below the dotted line. The pale red band spans Mean sharing to FullKV.
  Markers are staggered by method. Filled markers exceed FullKV.}
  \label{fig:inference-memory}
\end{figure*}

\section{Analysis and Discussion}
\label{sec:results-analysis}

\paragraph{Mean resident memory.}
Figure~\ref{fig:inference-memory} compares memory at prefill and decode for
the six methods. For each phase we average the resident budget over all
test requests, including model weights, fixed buffers, and allocated KV
storage. The shaded band marks the target range between Mean sharing and
FullKV. DLA falls inside the band in both phases on all six backbone--task
combinations. DLA-SW starts above FullKV on MATH-500 and MBPP+ on both
backbones. On MATH-500 the ordering reverses during decoding. For example,
on Huginn the mean rises from 13.70 to 17.95\,GiB for FullKV and from
13.85 to 14.79\,GiB for DLA-SW. As the history grows, more tokens fall outside the fixed raw window and can be stored in compressed form. On MBPP+ the DLA-SW decode mean remains just above FullKV on both backbones. LLA
and HLA also exceed FullKV on MBPP+ in both phases, where their added
weights account for a larger share of the resident budget.

\paragraph{Peak memory usage.}
Peak memory usage includes temporary workspace during each phase. Both DLA variants fall inside the band at decode on all six backbone-task combinations. On Huginn/MATH-500, FullKV peaks at 44.00\,GiB during decoding, compared with 28.10\,GiB for DLA and 28.29\,GiB for DLA-SW. Prefill shows a different pattern on MBPP+. On Ouro, DLA and DLA-SW reach 7.967 and 8.060\,GiB, just above FullKV at 7.958\,GiB. On Huginn, only DLA-SW exceeds FullKV among the two variants during prefill. LLA and HLA exceed the FullKV peak on MBPP+ in both phases on both backbones. On QASPER, all four learned methods stay within the band in every panel. The QASPER peaks describe replays of saved generations. For Ouro/DLA-SW and Huginn/FullKV, the greedy replay predictions diverged from the saved tokens.

\begin{table}[!b]
  \centering
  \footnotesize
  \setlength{\tabcolsep}{2pt}
  \caption{DLA scores and cumulative training-update time on eight accelerator cards.
  The time ratio is 8-step interleaving time divided by 2-pass prefill time.
  Timings exclude calibration and evaluation.}
  \label{tab:two-pass}
  \begin{tabular*}{\columnwidth}{@{\extracolsep{\fill}}lrrrrr@{}}
    \toprule
    & \multicolumn{2}{c}{8-step} & \multicolumn{2}{c}{2-pass} & \\
    \cmidrule(lr){2-3}\cmidrule(lr){4-5}
    Task & Score & Minutes & Score & Minutes & Time ratio\\
    \midrule
    \rowcolor{backbonerow}
    \multicolumn{6}{c}{\textbf{Ouro}}\\
    \midrule
    MATH-500 & 44.40 & 177.69 & 41.00 & 16.82 & 10.56\(\times\) \\
    MBPP+    & 42.06 &  33.23 & 40.21 &  6.58 &  5.05\(\times\) \\
    QASPER   & 41.78 & 180.26 & 42.92 & 14.92 & 12.08\(\times\) \\
    \midrule
    \rowcolor{backbonerow}
    \multicolumn{6}{c}{\textbf{Huginn}}\\
    \midrule
    MATH-500 & 10.60 & 264.74 &  9.80 &  48.72 & 5.43\(\times\) \\
    MBPP+    & 21.96 &  85.04 & 19.58 &  11.36 & 7.49\(\times\) \\
    QASPER   & 35.51 & 512.05 & 36.72 & 107.17 & 4.78\(\times\) \\
    \bottomrule
  \end{tabular*}
\end{table}

\paragraph{Eight-step interleaving versus two-pass prefill.}
We vary the training schedule while holding the DLA architecture, training
data, optimizer schedule, and inference rule fixed. Our eight-step
schedule adapts interleaved parallel training from
\citet[Sec.~3.1 and App.~D.6]{huang2026lrt}. We refine eight disjoint
groups of token positions in turn, so each group can read cache entries
updated by earlier groups. For two-pass prefill, we adapt the two-pass
fine-tuning procedure of HLA~\citep[Sec.~4.2 and App.~E]{chen2026hla}
to DLA. The first pass encodes native KV into DLA's cache. In the second
pass, each position reads the first-pass codes for earlier tokens and
uses its own native KV for the current token. We compute the training
loss on this second pass and backpropagate through both.

Eight-step interleaving scores higher on MATH-500 and MBPP+ on both backbones, while two-pass training scores higher on both QASPER evaluations (Table~\ref{tab:two-pass}). On MATH-500, it gains 3.40 accuracy points on
Ouro and 0.80 on Huginn. On MBPP+, the corresponding gains are 1.85 and
2.38 pass@1 points. QASPER favors two-pass prefill by 1.14 F1 points on
Ouro and 1.21 on Huginn.

Interleaving takes \(4.78\) to \(12.08\) times as much training-update
time across the six runs. On Ouro/MATH-500, raising accuracy from 41.00
to 44.40 takes 177.69 minutes versus 16.82 for two-pass prefill. On
Huginn/QASPER, two-pass prefill improves F1 from 35.51 to 36.72
while reducing training time from 512.05 to 107.17 minutes.

\paragraph{Sliding-window size in DLA-SW.}
We next vary how much recent history DLA-SW retains in native KV.
The main experiments use a window of \(W=128\) tokens. We also train and
evaluate DLA-SW at \(W=64\) and \(W=256\), matching the causal training
block length to the window (\(B=W\)) in all three configurations.
Table~\ref{tab:dla-sw-window} gives the task scores and memory costs.

\begin{table}[!htb]
  \centering
  \footnotesize
  \setlength{\tabcolsep}{2pt}
  \caption{DLA-SW scores and memory (GiB) by window size \(W\).
  Scores are accuracy on MATH-500, pass@1 on MBPP+, and F1 on QASPER
  (all on a 0--100 scale). Within each three-row group, bold marks the
  highest score and the minimum in each memory column. Means are resident
  budgets averaged over test requests.}
  \label{tab:dla-sw-window}
  \begin{tabular*}{\columnwidth}{@{\extracolsep{\fill}}lrrrrrr@{}}
    \toprule
    & & & \multicolumn{2}{c}{Prefill} & \multicolumn{2}{c}{Decode} \\
    \cmidrule(lr){4-5}\cmidrule(l){6-7}
    Task & \(W\) & Score & Mean & Peak & Mean & Peak \\
    \midrule
    \rowcolor{backbonerow}
    \multicolumn{7}{c}{\textbf{Ouro}} \\
    \midrule
             &  64 & 42.00 & \textbf{5.468} & \textbf{8.089} & 5.717 & \textbf{10.475} \\
    MATH-500 & 128 & \textbf{46.40} & 5.515 & 8.249 & \textbf{5.711} & 10.484 \\
             & 256 & 44.60 & 5.609 & 8.229 & 5.807 & 10.614 \\
    \cmidrule{1-7}
             &  64 & 50.00 & \textbf{5.463} & \textbf{8.014} & \textbf{5.485} & \textbf{8.089} \\
    MBPP+    & 128 & 46.83 & 5.510 & 8.060 & 5.532 & 8.102 \\
             & 256 & \textbf{50.79} & 5.604 & 8.157 & 5.625 & 8.196 \\
    \cmidrule{1-7}
             &  64 & \textbf{42.49} & \textbf{6.370} & \textbf{9.118} & \textbf{6.387} & \textbf{9.135} \\
    QASPER   & 128 & 41.98 & 6.417 & 9.166 & 6.434 & 9.182 \\
             & 256 & 40.51 & 6.511 & 9.262 & 6.528 & 9.275 \\
    \midrule
    \rowcolor{backbonerow}
    \multicolumn{7}{c}{\textbf{Huginn}} \\
    \midrule
             &  64 & 10.40 & \textbf{13.692} & \textbf{20.831} & \textbf{14.568} & \textbf{27.926} \\
    MATH-500 & 128 &  9.80 & 13.853 & 21.014 & 14.795 & 28.291 \\
             & 256 & \textbf{10.80} & 14.175 & 21.679 & 15.111 & 28.771 \\
    \cmidrule{1-7}
             &  64 & 20.90 & \textbf{13.676} & \textbf{20.394} & \textbf{13.715} & 21.272 \\
    MBPP+    & 128 & \textbf{21.96} & 13.837 & 20.556 & 13.873 & \textbf{20.859} \\
             & 256 & 20.11 & 14.160 & 20.864 & 14.199 & 21.705 \\
    \cmidrule{1-7}
             &  64 & \textbf{37.78} & \textbf{15.695} & \textbf{23.717} & \textbf{15.726} & \textbf{23.830} \\
    QASPER   & 128 & 37.45 & 15.856 & 23.877 & 15.884 & 23.987 \\
             & 256 & 36.64 & 16.178 & 24.152 & 16.210 & 24.263 \\
    \bottomrule
  \end{tabular*}
\end{table}

As derived in Section~\ref{sec:dla-sliding}, for a fixed history of
\(T\) tokens DLA-SW stores a shared code for
every token and keeps native KV from every loop for the most recent
\(\min(T,W)\) tokens. For histories longer than both windows under
comparison, each additional window slot therefore costs one token of
native KV per loop. On all three tasks, widening the window from 64
to 256 raises the mean prefill budget by 0.141\,GiB on Ouro and 0.483\,GiB on
Huginn. Decode budgets also depend on how many tokens the model generates,
and measured peaks include temporary workspace. For example, Huginn's
mean decode budget on MBPP+ rises from 13.715 to 13.873\,GiB between
64 and 128, even as its measured peak falls. Peak measurements use the
longest saved request in each run at 64 and 256, and the test-set maximum
for Ouro/MATH-500 at 128. On QASPER, greedy replay diverged from the saved
generation for Ouro at 128 and Huginn at 256.

The value of retaining more native KV depends on both the task and the backbone with training block length tied to inference window size. On QASPER, 64 tokens gives the highest F1 and the lowest memory in all four columns on both models. On MATH-500, Ouro scores highest at
128 tokens and Huginn at 256. On MBPP+, that ordering reverses.
Ouro scores 46.83 pass@1 at 128 tokens and 50.79 at 256.
The gain from a wider window can be small. On Huginn/MATH-500,
increasing \(W\) from 64 to 256 solves
two more problems out of 500 at an additional mean decode cost of
0.543\,GiB per request. In deployment, we would measure peak memory at
the intended context and generation lengths, then use validation scores
on the target task and backbone to choose among the windows that fit.

%% file: relatedwork.tex
\section{Related Work}
\label{sec:relatedwork}

\paragraph{Looped language models and test-time computation.}
Looped language models improve computational depth by repeatedly applying a shared Transformer block. Universal Transformer~\citep{dehghani2019universal} introduces recurrent computation over token representations, while more recent looped language models such as Huginn~\citep{geiping2025huginn} and Ouro~\citep{zhu2025ouro} explore repeated computation for language modeling and reasoning. 
LoopCoder applies recurrent computation to code generation~\citep{loopcoder}, and LoopCoder-v2 studies how the choice of loop count affects code generation~\citep{loopcoderv2}. Related work surveys code models and agents~\citep{yang2025code}, describes the IQuest-Coder-V1 model family~\citep{yang2026iquest}, and develops code models for industrial applications~\citep{yang2026incoder32bcodefoundationmodel}.
Each recurrent step produces distinct keys and values for subsequent tokens to attend to. DLA reduces the storage cost of these states by compressing each token's trajectory across steps.

\paragraph{KV cache compression and latent attention.}
A complementary line of work reduces the storage or access cost of attention through head sharing, memory-efficient kernels, recurrent memory, token selection, local windows, latent representations, and quantization. Multi-query and grouped-query attention reduce the number of stored key--value heads~\citep{shazeer2019mqa,ainslie2023gqa}, while systems such as FlashAttention reduce memory traffic during attention computation~\citep{dao2022flashattention,dao2023flashattention2}. Some methods retain only important tokens or heads. H$_2$O and Scissorhands retain selected historical tokens~\citep{zhang2023h2o,liu2023scissorhands}. SnapKV selects prompt positions using a recent observation window~\citep{li2024snapkv}, and PyramidKV varies the cache budget across layers~\citep{cai2024pyramidkv}. StreamingLLM retains initial tokens and a recent window~\citep{xiao2023streamingllm}. DuoAttention keeps the full history for retrieval heads and a restricted history for streaming heads~\citep{xiao2024duoattention}.
Quantization methods such as KIVI~\citep{liu2024kivi} and KVQuant~\citep{hooper2024kvquant} reduce the number of bits used to store each cached value. Latent-memory methods reduce the number of values stored per token by encoding historical KV states in a lower-dimensional representation. MLA shares a latent KV representation across attention heads~\citep{deepseek2024v2}. LLA compresses each head's KV trajectory across loops and reconstructs the state needed by each loop on demand~\citep{oneill2026lla}. HLA retains exact KV states in a recent window and attends to older tokens through latents shared across heads~\citep{chen2026hla}. In contrast, the proposed DLA preserves a full-dimensional cross-loop mean and compresses only the loop-specific contrasts, which is specifically designed for recurrent KV trajectories.

\paragraph{Training-inference consistency.}

Scheduled sampling and sequence-level training address the shift from reference prefixes to model-generated prefixes~\citep{bengio2015scheduled,ranzato2016sequence}. A related state-distribution issue arises in imitation learning~\citep{ross2011dagger}. In a looped model, cache construction introduces an additional dependency even on a fixed prefix. HLA uses a second pass to approximate the resulting decoding history~\citep{chen2026hla}. Under the same prefix and with block length $B \leq W$, DLA-SW blockwise training preserves the cache read--write dependencies of token-sequential inference. This design provides a dependency-consistent training procedure while retaining the computational efficiency of block-parallel updates.